\documentclass[10pt,twocolumn,letterpaper]{article}
\usepackage[pagenumbers]{cvpr}

\usepackage[T1]{fontenc}
\usepackage{tabularx}
\usepackage{placeins}

\usepackage{cuted} 

\usepackage{currfile} 

\usepackage{caption} 

\definecolor{cvprblue}{rgb}{0.21,0.49,0.74}
\usepackage[breaklinks,colorlinks,allcolors=cvprblue]{hyperref}
\title{On-Policy Distillation for Compact VLM Planners in Physical Harnesses}
\author{Junhong Li$^{1}$ \quad Yifan Niu$^{1}$ \quad Han Xiao$^{1}$ \quad Dongyi Liu$^{1}$\\
Chen Zhang$^{1}$ \quad Yan Zhou$^{2}$ \quad Jia Li$^{1}$\\[3pt]
{\normalsize $^{1}$The Hong Kong University of Science and Technology (Guangzhou)}\\
{\normalsize $^{2}$Zhejiang CreateLink Technology}
}
\begin{document}
\maketitle
\begin{abstract}
Large vision-language models (VLMs) provide strong planning capabilities, but calling
them at every decision step adds latency to robot execution. This motivates transferring
their capabilities to compact planners. A straightforward approach is to train a compact
planner on teacher demonstrations through supervised fine-tuning (SFT). However, these
demonstrations may not cover situations caused by the student's own errors. Such errors
can compound over successive decisions. To address this mismatch, we apply on-policy distillation
(OPD) to VLM planning through a fixed physical harness. The student collects both
successful and failed interactions, and a frozen teacher provides next-token targets
under the same observations, tool feedback, and response prefixes.
Fresh rollouts after every update keep supervision aligned with the student's changing
behavior.
Our 4B planner achieves 65.1\% success on LIBERO-Pro and 59.57\% on a 700-case
LIBERO-Plus subset, outperforming offline SFT by 7.75 and 4.43 percentage points,
respectively. On the Plus subset, it also reduces output tokens per episode by
41.2\%. In shared-request replay tests, it delivers
3.15$\times$ the output throughput of the 27B teacher.
Code will be released at {\urlstyle{same}\url{https://github.com/LilRodriguez/opd4phyAgent}}.
\end{abstract}

\section{Introduction}
\label{sec:intro}
\begin{figure}[t]
  \centering
  \includegraphics[width=\columnwidth]{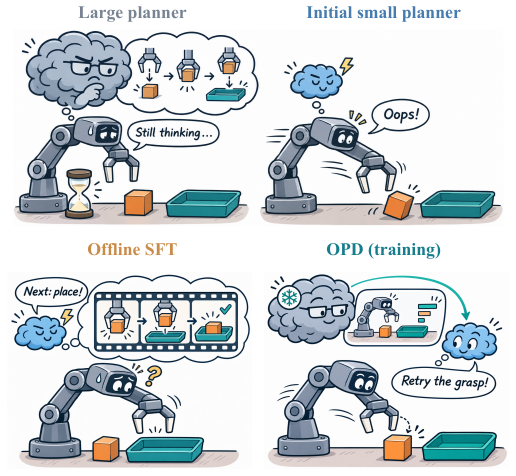}
  \caption{\textbf{Why on-policy distillation for embodied planners?}
  Large planners introduce delays; compact planners can make execution errors.
  SFT learns from recorded demonstrations, whereas OPD supervises the student's
  own interaction histories. Scenes are illustrative.}
  \label{fig:planner-compression}
\end{figure}



Advances in visual understanding and spatial reasoning have enabled vision-language
models (VLMs) to serve as planners in embodied agents~\cite{zhang2026harnessvla,liu2026guava}.
These models interpret object relationships, select robot actions through tool calls,
and use execution feedback to guide subsequent decisions. For example, Harness VLA
uses GPT-5.5 and Claude Opus 4.7 as planners to coordinate analytic tools and frozen
VLA primitives. With task-specific memory, these planners achieve strong manipulation
performance under changes in task instructions and object positions~\cite{zhang2026harnessvla}.

\looseness=-1
However, repeatedly querying large closed-source VLMs adds substantial inference
latency to robot execution~\cite{liu2026guava}. At each decision step, the robot waits
for the planner's response before issuing the next tool action. These delays limit
the use of such planners in applications that require rapid responses. Distilling
their planning capabilities into compact models offers a way to reduce this delay
while retaining the same robot tools~\cite{ravichandran2025prism,liu2026guava}.
We study whether distillation can improve compact planners' task capability
while maintaining efficient inference.

\looseness=-1
Recent work uses offline supervised fine-tuning (SFT) to distill planning
capabilities from large teachers into smaller models. PRISM distills
teacher-generated plans for on-device robot planning~\cite{ravichandran2025prism},
while Guava uses executed teacher trajectories and perturbation branches to
transfer the teacher's planning capabilities~\cite{liu2026guava}.
However, training on fixed demonstrations creates a mismatch between training and
deployment. During SFT, the student predicts tokens from recorded prefixes; during
deployment, it conditions on its own previous predictions. An early error changes
the prefix for later predictions, allowing errors to accumulate as generation
continues~\cite{agarwal2024gkd}.
In embodied planning, action errors can also cause the student's observations to
diverge from those in the demonstrations. For example, a failed grasp leaves the
object on the table and requires another grasp attempt, while the demonstration
proceeds to placement (Figure~\ref{fig:planner-compression}, lower left).

To address this mismatch, we apply on-policy distillation
(OPD)~\cite{agarwal2024gkd} to compact VLM planners for embodied agents. The student collects rollouts on training set tasks and the teacher provides next-token probabilities at the student's own prefixes. The student thus receives targeted
feedback on predictions made along its own generation history, including those
affected by earlier mistakes (Figure~\ref{fig:planner-compression}, lower right). Collecting fresh rollouts after each update keeps supervision aligned with the changing student policy. This follows the principle of
on-policy imitation learning: obtain expert supervision on histories visited by the
learner~\cite{ross2011dagger,lin2020imitkd}.
The frozen teacher conditions
on the student's recorded observations, tool feedback, retrieved
memory, and response prefixes, while the tool interfaces and executor remain fixed.
On LIBERO-Pro~\cite{zhou2025liberopro}, our 4B planner achieves 65.1\% success across
800 evaluation episodes, exceeding offline SFT by 7.75 percentage points.
On a fixed 700-case LIBERO-Plus subset~\cite{fei2025liberoplus,fan2026captainpipelineposttrainingcodeaspolicy},
it achieves 59.57\% success, surpassing SFT by 4.43 points while reducing output
tokens per episode by 41.2\%.
Replaying 32 shared requests under matched hardware and serving conditions, it
achieves 3.15$\times$ the output throughput of the 27B teacher.
These results show that on-policy distillation improves compact planners' task
performance while preserving their inference-efficiency advantage over larger models.
Our main contributions are as follows:

\begingroup
\renewcommand{\labelitemi}{$\bullet$}
\begin{itemize}
    \item We develop an on-policy distillation approach for embodied planning,
    transferring a large teacher's planning capabilities to a smaller student
    through supervision on student-generated interaction histories.
    \item We demonstrate higher task success than offline SFT on LIBERO-Pro
    and a fixed 700-case LIBERO-Plus subset, with gains of 7.75 and 4.43 percentage
    points, respectively.
    \item We show that the OPD student reduces output-token costs relative to
    SFT on both benchmarks and delivers 3.15$\times$ the teacher's output throughput
    in shared-request replay.
\end{itemize}
\endgroup

\section{Related Work}
\label{sec:related}

\paragraph{VLM-based robotic planning.}
Recent systems connect foundation models to robot execution through structured
action interfaces. ASPIRE writes and refines robot control programs using execution
feedback, accumulating reusable skills~\cite{lu2026aspire}. Show-Harness lets a VLM
select discrete semantic action units that embodiment-specific interpreters convert
into robot motion~\cite{chen2026show}. Harness VLA uses a memory-guided planner to
coordinate perception, analytic motion, and frozen VLA
primitives~\cite{zhang2026harnessvla}. These systems separate semantic decisions
from their physical execution, allowing a planner to select reusable skills and
revise its decisions using returned observations. Their interfaces determine what
the planner can express and what feedback it receives. We study the planner in this type of system,
using teacher distributions as supervision without an additional task-reward objective.
We keep the execution interface fixed and focus on how the planner learns from
its own interactions within that interface.

\paragraph{Compact robotic planners.}
PRISM synthesizes tasks and teacher-generated plans to train small language models as
on-device replacements for robot planners~\cite{ravichandran2025prism}. Its synthetic-data
pipeline spans mapping and exploration, manipulation, and household assistance,
reducing reliance on cloud-hosted planning. Guava trains a compact
tool-using VLM on executed teacher trajectories from simulation, augments coverage with
perturbation branches, and studies reinforcement-learning refinement~\cite{liu2026guava}.
Guava also emphasizes iterative perception--reasoning--action loops, semantic
action abstractions, and multimodal observations as ingredients of an effective
harness~\cite{liu2026guava}. These studies establish teacher-generated planning
data and suitable interfaces as a route to compact planners. Broadening demonstration
coverage and adapting supervision to the current student address different aspects
of the training problem. Our study examines whether supervision on student-generated rollouts can
improve on offline imitation of teacher demonstrations, while retaining the
deployment advantages of a smaller planner.

\paragraph{On-policy distillation.}
DAgger addresses distribution shift by querying an expert on learner-visited states
~\cite{ross2011dagger}. Autoregressive imitation learning applies this perspective
to exposure bias in sequence generation~\cite{lin2020imitkd}. GKD obtains teacher
feedback on student-generated sequences and permits different distribution-matching
losses~\cite{agarwal2024gkd}. This separates the choice of training histories from
the divergence used to compare teacher and student predictions.
ProteinOPD extends student-trajectory supervision to protein preference alignment
with multiple teachers~\cite{zhang2026proteinopd}.
In robotics, VLA-OPD queries a frozen teacher on student-visited states and distills
action-token distributions with reverse KL~\cite{zhong2026vlaopd}. REPAIR uses
critic-weighted specialist action candidates to supervise a flow-based VLA, first
offline and then on observations collected by the student~\cite{jiang2026repair}.
Both motivate supervision on states arising from the learner's own execution.
We study this principle at the semantic planning level, keeping the physical
executor frozen and matching the teacher's next-token distributions with a
top-$K$ forward-KL surrogate. Here, student generation affects both later text
prefixes and, through tool execution, subsequent visual observations. Our supervision
conditions on both parts of this interaction history.

\section{Method}
\label{sec:method}
\begin{figure*}[t]
  \centering
  \includegraphics[width=\textwidth]{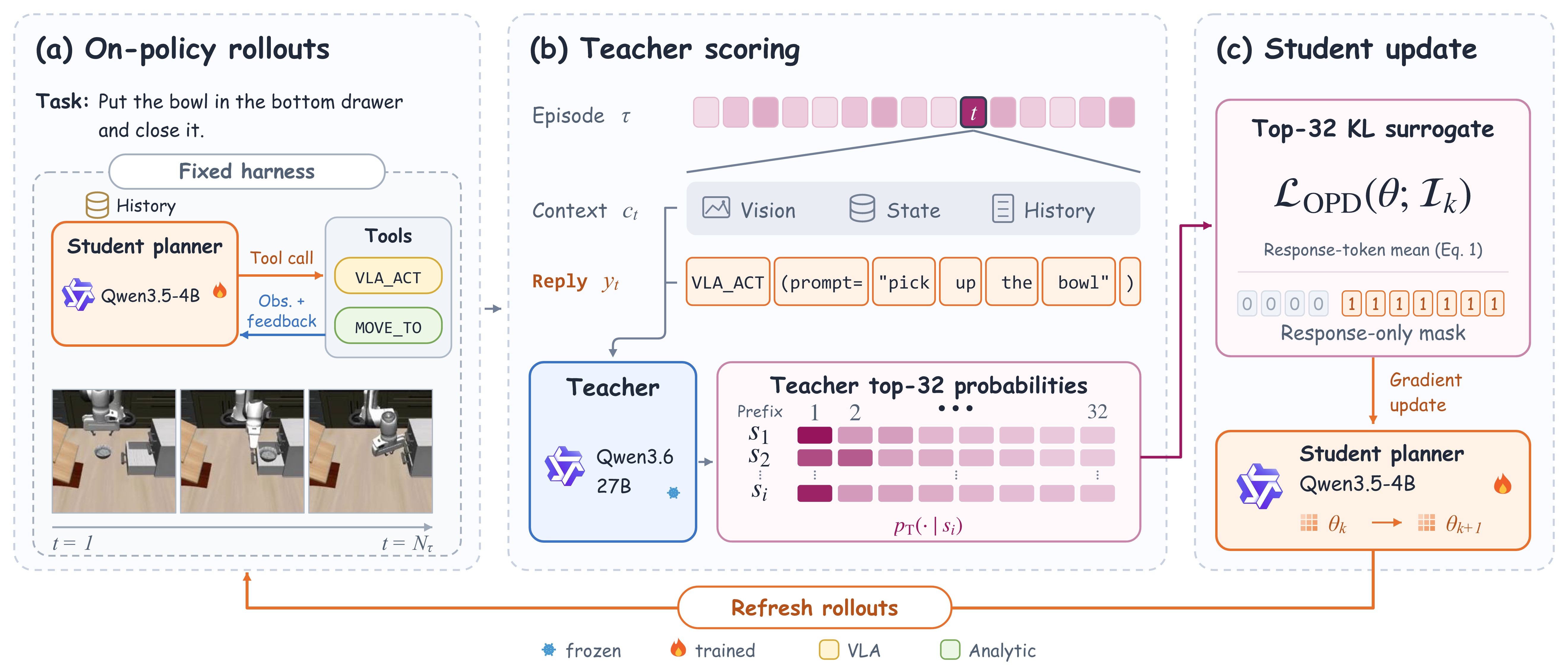}
  \caption{\textbf{On-policy distillation through a fixed physical harness.}
  (a) Student rollouts use fixed tools and memory $\mathcal M_{\mathrm L}$.
  (b) The teacher scores recorded prefixes $s_i=(c_t,y_{t,<n})$.
  Schematic heatmap rows are token positions (ellipses omit others); columns rank
  teacher top-32 candidates. (c) The student updates on response tokens using
  Equation~\ref{eq:opd}, then collects fresh rollouts.}
  \label{fig:direct-opd}
\end{figure*}

Our goal is to transfer a frozen VLM teacher's planning capability to a compact
student that controls the same physical harness. After SFT initialization on
successful teacher trajectories, we repeat three steps: the student executes
training tasks, the teacher supplies next-token targets on the recorded student
histories, and the student updates its parameters to match these targets
(Figure~\ref{fig:direct-opd}). This on-policy distillation loop~\cite{agarwal2024gkd}
trains the planner on the observations and response prefixes induced by its own decisions.

\subsection{Embodied interaction and notation}
\label{sec:rollouts}

An episode is one task attempt, from environment initialization to termination.
At planner turn $t$, context $c_t$ combines the task instruction, current visual
observations and available robot state, previous replies and tool feedback,
and retrieved memory passages. The planner generates one response $y_t$,
containing planning text and tool calls $a_t$. These calls access memory,
perception, analytic motion, or frozen VLA skills~\cite{zhang2026harnessvla}.
The harness executes $a_t$ and returns feedback $f_t$, such as images, tool
results, or execution errors, which updates the context to $c_{t+1}$.
Thus, a planner turn is one model response, not one low-level robot control step;
memory retrieval need not move the robot, whereas a VLA call can execute many
control steps.

The ordered records $(c_t,y_t,f_t)$ form an interaction trajectory $\tau$.
An episode ends on task completion or another termination condition, including
the interaction or time budget. Success is determined by the environment's
task-completion signal, not by the planner's final text response. The trajectory
records what the planner observed and generated; it does not require access to
the simulator's full physical state.

Within $y_t$, $n$ indexes a response token, rather than a spatial position or
environment step. We use $i=(e,t,n)$ to identify that token in episode $e$ of a
training batch. Its prediction prefix is $s_i=(c_t,y_{t,<n})$, where $y_{t,<n}$
contains the preceding response tokens. The supplementary notation table
summarizes these interaction and training quantities.

\subsection{Supervised initialization}
\label{sec:sft-initialization}

The frozen teacher executes original LIBERO training tasks through the same
harness, and successful trajectories provide SFT demonstrations. Both training
stages share a read-only memory bank $\mathcal M_{\mathrm L}$, constructed by
the teacher from training rollouts before demonstration collection.
For each teacher response, we assemble its context in interaction order:
the task prompt and observations, preceding replies, tool results, and any
retrieved memory passages. Each example pairs this context with the current
teacher reply.

SFT minimizes cross-entropy on the current reply's tokens, including analysis
text and tool calls. The prompt, previous replies, observations, tool returns,
and padding are masked from the loss. A memory-read call is a prediction target;
the returned memory text is context. This initialization teaches the student to
operate the harness before it collects its own training trajectories.

\subsection{On-policy rollouts and teacher supervision}
\label{sec:teacher-supervision}

At update $k$, the current student $p_{\mathrm S}^{\theta_k}$ collects a fresh
batch of episodes. We retain responses from successful and failed interactions,
with the harness, executor, and $\mathcal M_{\mathrm L}$ fixed. Student decisions
therefore determine both the prefixes within replies and the observations
encountered at later turns.

The frozen teacher $p_{\mathrm T}$ computes next-token distributions at each
recorded prefix $s_i$, providing token-level supervision on student-generated
sequences~\cite{agarwal2024gkd}. Both models receive the same recorded images,
tool feedback, retrieved passages, and preceding student tokens. The teacher
performs no additional retrieval or environment interaction.

At $s_i$, $p_{\mathrm T}(v\mid s_i)$ is the teacher's probability of candidate
next token $v$, and $p_{\mathrm S}^{\theta}(v\mid s_i)$ is the student's.
Both distributions use a shared vocabulary $\mathbb V$ with aligned token IDs.
Unlike a single demonstrated target token, this distribution preserves the
teacher's preferences among alternative continuations.
The sampled student token determines the next prefix, not the supervision target.
A failed student reply supplies conditioning prefixes, not ground-truth targets:
the targets are the teacher's distributions over candidate next tokens. Failed
interactions can therefore contribute supervision without complete
teacher-generated corrective trajectories.

\subsection{Update the student and refresh rollouts}
\label{sec:loss}

We update the student to match the teacher's next-token predictions at the
recorded positions. Let $\mathcal I_k$ contain all retained student response-token
positions in the batch and $M_k=|\mathcal I_k|$ be their total count across turns
and episodes. At each position $i$, $S_i\subset\mathbb V$ contains the teacher's
$K$ highest-probability token IDs. The inner sum below compares the two models
on these candidates, weighted by teacher probability; the outer sum averages
the resulting losses over response positions:
\begin{equation}
\begin{aligned}
&\mathcal L_{\mathrm{OPD}}(\theta;\mathcal I_k) = \\
&\frac{1}{M_k}\sum_{i\in\mathcal I_k}
\operatorname{clip}_{[0,C]}\!\left[
\sum_{v\in S_i}\bar p_{\mathrm T}(v\mid s_i)
\log\frac{\bar p_{\mathrm T}(v\mid s_i)}{\bar p_{\mathrm S}^{\theta}(v\mid s_i)}\right].
\end{aligned}
\label{eq:opd}
\end{equation}
Here, $\bar p_{\mathrm T}$ and $\bar p_{\mathrm S}^{\theta}$ are the teacher and
student probabilities after a numerical floor. Probabilities are normalized
over the full vocabulary before sampling filters, without renormalizing the
selected top-$K$ entries. Since the partial sum can be negative, we clip each
position's loss to $[0,C]$. Equation~\ref{eq:opd} is therefore a clipped,
truncated forward-KL surrogate. Section~\ref{sec:benchmark} specifies the loss
temperatures, numerical floor, and truncation and clipping settings.

The supervised positions include all generated response tokens, covering analysis
text and tool calls, including memory reads. Task inputs, images, retrieved
passages, tool outputs, and padding provide context but do not enter
$\mathcal I_k$. Each generated token is supervised once at its original position,
not again when reused as history. Averaging by $M_k$ weights response tokens
equally, without success-based weighting or an additional task reward.

For this update, the collected prefixes, selected token sets, and teacher targets
are fixed; gradients flow only through the student probabilities. After one
optimizer step, we collect a new batch with the updated student and repeat the
supervision procedure. This refresh keeps the training histories tied to the
current policy, without differentiating through sampling or environment
transitions. At deployment, the trained student operates through the harness
without querying the teacher.

\section{Experiments}
\label{sec:experiments}

We evaluate task capability (\textbf{RQ1}) and inference efficiency (\textbf{RQ2})
after training on original LIBERO-130.

\subsection{Training and evaluation settings}
\label{sec:benchmark}

Table~\ref{tab:training-settings} summarizes the data splits and identifies the rollout
environments and models that generate training and evaluation memory.

\paragraph{Training data.}
Throughout the paper, SFT denotes the planner trained for 400 supervised steps,
while OPD denotes the planner trained for 200 supervised steps followed by 50
on-policy distillation updates. Within each teacher--student pair, both procedures
start from the same released post-trained student checkpoint and use only original
LIBERO-130~\cite{liu2023libero}: LIBERO-90 plus
the 40 Spatial, Object, Goal, and LIBERO-10 tasks. Initial-state IDs 0--39 are used for
training and 40--49 for validation.
We collect successful teacher harness interactions for SFT and fresh student interactions
for OPD in this training partition. The released Plus observation--action
demonstrations~\cite{fei2025liberoplus}\footnote{\href{https://huggingface.co/datasets/Sylvest/libero_plus_rlds}{Official LIBERO-Plus training dataset}.}
do not provide planner tool-call targets and are not used for our planner training.
Checkpoints, prompts, and training hyperparameters are selected on original-LIBERO validation. The same selected checkpoint from
each training run is used for Pro and a fixed LIBERO-Plus subset.
Pro configurations and Plus perturbations are excluded from weight training and
checkpoint selection.

\begin{table*}[t]
\centering
\caption{\textbf{Data splits and memory sources.} The same trained checkpoints are evaluated on both benchmarks. Memory banks are shared across planners and held read-only.}
\label{tab:training-settings}
\small
\setlength{\tabcolsep}{5pt}
\renewcommand{\arraystretch}{1.12}
\begin{tabularx}{\textwidth}{@{}>{\raggedright\arraybackslash}p{0.18\textwidth}
>{\raggedright\arraybackslash}X >{\raggedright\arraybackslash}X@{}}
\toprule
\textbf{Setting} & \textbf{LIBERO-Pro} & \textbf{LIBERO-Plus subset} \\
\midrule
Training & \multicolumn{2}{l@{}}{Original LIBERO-130, initial-state IDs 0--39~\cite{liu2023libero}} \\
Validation & \multicolumn{2}{l@{}}{Original LIBERO-130, initial-state IDs 40--49} \\
Training memory & \multicolumn{2}{l@{}}{Teacher rollouts on the LIBERO training split} \\
\midrule
Evaluation & 80 Task/Swap configurations $\times$ states 1--10; 800 episodes~\cite{zhou2025liberopro}
& CaPtain's 700 cases (100/category); initial-state index 0, seed 11~\cite{fan2026captainpipelineposttrainingcodeaspolicy} \\
Evaluation memory & Official RPent bank on Pro
& Our bank: Qwen3.6-27B teacher rollouts on Plus \\
\bottomrule
\end{tabularx}
\end{table*}

\begin{table*}[t]
\centering
\caption{\textbf{Success rate (\%) on LIBERO-Pro.}
Our planners share released RPent memory and use seeds 1--10 (100 episodes per cell).
$\dagger$: published results from Harness VLA, Table~3~\cite{zhang2026harnessvla}, under source protocols.
CaP-X and RATS average only six reported Task/Swap conditions. Mem. indicates
external memory; ``--'' means no comparable setting is reported. In score columns,
``/'' means unreported.
Bold marks column maxima among students within each size group, including ties.}
\label{tab:diagnostic}
\footnotesize
\setlength{\tabcolsep}{2.5pt}
\renewcommand{\arraystretch}{1.06}
\begin{tabular*}{\textwidth}{@{\extracolsep{\fill}}lc*{9}{r}@{}}
\toprule
Method & Mem. & \multicolumn{2}{c}{Spatial} & \multicolumn{2}{c}{Object} & \multicolumn{2}{c}{Goal} & \multicolumn{2}{c}{LIBERO-10} & Overall \\
\cmidrule(lr){3-4}\cmidrule(lr){5-6}\cmidrule(lr){7-8}\cmidrule(lr){9-10}
 & & Task & Swap & Task & Swap & Task & Swap & Task & Swap & \\
\midrule
\multicolumn{11}{@{}l}{\textit{Reported VLA and agent baselines}} \\
OpenVLA~\cite{kim2024openvla}$^{\dagger}$ & -- & 0 & 0 & 0 & 0 & 0 & 0 & 0 & 0 & 0.0 \\
$\pi_0$~\cite{black2025pi0}$^{\dagger}$ & -- & 0 & 0 & 0 & 2 & 0 & 0 & 0 & 0 & 0.3 \\
$\pi_{0.5}$~\cite{physicalintelligence2025pi05}$^{\dagger}$ & -- & 1 & 20 & 1 & 17 & 2 & 38 & 1 & 8 & 11.0 \\
MolmoAct~\cite{lee2025molmoact}$^{\dagger}$ & -- & 0 & 0 & 0 & 6 & 0 & 0 & 6 & 0 & 1.5 \\
NORA~\cite{hung2025nora}$^{\dagger}$ & -- & 0 & 0 & 0 & 0 & 0 & 0 & 0 & 0 & 0.0 \\
X-VLA~\cite{zheng2025xvla}$^{\dagger}$ & -- & 0 & 0 & 8 & 2 & 9 & 1 & 10 & 0 & 3.8 \\
AtomVLA~\cite{sun2026atomvla}$^{\dagger}$ & -- & 1 & 16 & 0 & 10 & 11 & 2 & 9 & 1 & 6.3 \\
$\pi_{\mathrm{RLinf}}$ alone~\cite{yu2026rlinf}$^{\dagger}$ & -- & 42 & 59 & 71 & 78 & 45 & 42 & 49 & 14 & 50.0 \\
CaP-X~\cite{fu2026capx}$^{\dagger}$ & -- & 14 & 12 & 18 & 22 & 17 & 26 & / & / & 18.2 \\
RATS~\cite{zhang2026rats}$^{\dagger}$ & -- & 31 & 29 & 63 & 61 & 36 & 43 & / & / & 43.8 \\
\midrule
\multicolumn{11}{@{}l}{\textit{References with LIBERO-Pro task memory}} \\
Harness VLA / Codex (GPT-5.5)~\cite{zhang2026harnessvla}$^{\dagger}$ & yes & 81 & 69 & 94 & 91 & 75 & 66 & 52 & 49 & 72.1 \\
Harness VLA / Claude Code (Opus 4.7)~\cite{zhang2026harnessvla}$^{\dagger}$ & yes & 94 & 80 & 88 & 90 & 87 & 87 & 71 & 62 & 82.4 \\
\midrule
\multicolumn{11}{@{}l}{\textbf{Qwen3.6-27B} $\rightarrow$ \textbf{Qwen3.5-4B}} \\
Teacher (Qwen3.6-27B) & yes & 82 & 78 & 83 & 84 & 68 & 68 & 61 & 41 & 70.6 \\
Initial planner (Qwen3.5-4B) & yes & 41 & 33 & 48 & 52 & 38 & 46 & 15 & 11 & 35.5 \\
SFT (4B) & yes & \textbf{84} & 76 & 75 & 71 & 62 & 59 & 21 & 11 & 57.4 \\
\textbf{OPD (ours, 4B)} & yes & \textbf{84} & \textbf{82} & \textbf{83} & \textbf{85} & \textbf{64} & \textbf{62} & \textbf{29} & \textbf{32} & \textbf{65.1} \\
\midrule
\multicolumn{11}{@{}l}{\textbf{Qwen3.8-27B} $\rightarrow$ \textbf{Qwen3.5-9B}} \\
Teacher (Qwen3.8-27B) & yes & 89 & 74 & 93 & 85 & 67 & 66 & 66 & 52 & 74.0 \\
Initial planner (Qwen3.5-9B) & yes & 13 & 21 & 26 & 25 & 26 & 23 & 13 & 4 & 18.9 \\
SFT (9B) & yes & 86 & \textbf{82} & \textbf{94} & 85 & 54 & 62 & 32 & 26 & 65.1 \\
\textbf{OPD (ours, 9B)} & yes & \textbf{90} & 80 & 93 & \textbf{86} & \textbf{60} & \textbf{65} & \textbf{42} & \textbf{33} & \textbf{68.6} \\
\bottomrule
\end{tabular*}
\end{table*}

\begin{table*}[t]
\centering
\caption{\textbf{Success rate (\%) on the LIBERO-Plus subset.}
All planners use CaPtain's released 700-case subset (100 cases per category)~\cite{fan2026captainpipelineposttrainingcodeaspolicy}
and share teacher-built Plus memory. Each unique case is counted once.
Bold marks column maxima among students within each size group, including ties.}
\label{tab:plus}
\footnotesize
\setlength{\tabcolsep}{3pt}
\renewcommand{\arraystretch}{1.06}
\begin{tabular*}{\textwidth}{@{\extracolsep{\fill}}l*{8}{r}@{}}
\toprule
Method & Camera & Robot & Language & Light & Background & Noise & Layout & Overall \\
\midrule
\multicolumn{9}{@{}l}{\textbf{Qwen3.6-27B} $\rightarrow$ \textbf{Qwen3.5-4B}} \\
Teacher (Qwen3.6-27B) & 57.0 & 60.0 & 66.0 & 63.0 & 69.0 & 60.0 & 64.0 & 62.71 \\
Initial planner (4B) & 17.0 & 21.0 & 34.0 & 30.0 & 23.0 & 24.0 & 27.0 & 25.14 \\
SFT (4B) & 48.0 & 50.0 & \textbf{64.0} & 63.0 & 48.0 & 52.0 & \textbf{61.0} & 55.14 \\
\textbf{OPD (ours, 4B)} & \textbf{50.0} & \textbf{55.0} & 63.0 & \textbf{67.0} & \textbf{66.0} & \textbf{58.0} & 58.0 & \textbf{59.57} \\
\midrule
\multicolumn{9}{@{}l}{\textbf{Qwen3.8-27B} $\rightarrow$ \textbf{Qwen3.5-9B}} \\
Teacher (Qwen3.8-27B) & 76.0 & 68.0 & 70.0 & 69.0 & 78.0 & 66.0 & 74.0 & 71.57 \\
Initial planner (9B) & 26.0 & 50.0 & 40.0 & 29.0 & 28.0 & 35.0 & 24.0 & 33.14 \\
SFT (9B) & 67.0 & 60.0 & 70.0 & 65.0 & 73.0 & 57.0 & 68.0 & 65.71 \\
\textbf{OPD (ours, 9B)} & \textbf{72.0} & \textbf{63.0} & \textbf{71.0} & \textbf{66.0} & \textbf{76.0} & \textbf{63.0} & \textbf{70.0} & \textbf{68.71} \\
\bottomrule
\end{tabular*}
\end{table*}

\begin{table*}[t]
\centering
\caption{\textbf{Inference speed.}
All planners replay the same 32 LIBERO-Pro requests on two A800 GPUs
(TP2, concurrency 8). TPS includes prefill; TTFT and TPOT are per request.
Environment execution is excluded. Settings are in Section~\ref{sec:benchmark}.}
\label{tab:efficiency}
\small
\setlength{\tabcolsep}{4pt}
\renewcommand{\arraystretch}{1.15}
\begin{tabular*}{\textwidth}{@{\extracolsep{\fill}}l*{5}{c}@{}}
\toprule
Model & TPS & \multicolumn{2}{c}{TTFT (ms) $\downarrow$} & \multicolumn{2}{c}{TPOT (ms/token) $\downarrow$} \\
\cmidrule(lr){3-4}\cmidrule(lr){5-6}
 & (tokens/s) $\uparrow$ & Mean & P95 & Mean & P95 \\
\midrule
Qwen3.6-27B & 30.02 & 25,369 & 57,177 & 174.48 & 382.11 \\
Qwen3.5-9B & 66.10 & 11,774 & 33,116 & 60.48 & 144.16 \\
Qwen3.5-4B & 94.68 & 8,304 & 24,060 & 39.42 & 93.84 \\
\bottomrule
\end{tabular*}
\end{table*}

\begin{figure*}[t]
  \centering
  \includegraphics[width=\textwidth]{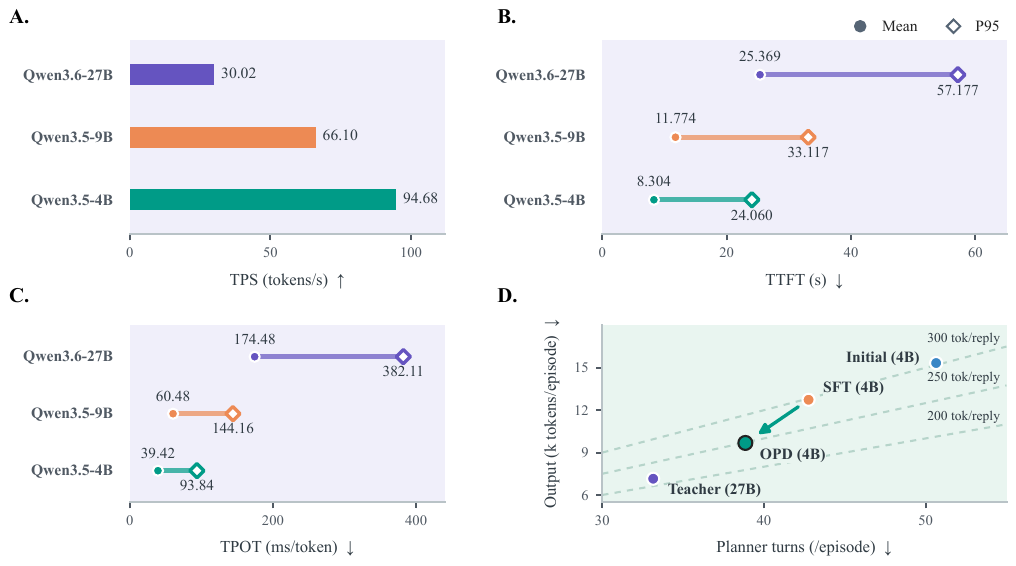}
  \caption{\textbf{Inference speed and interaction workload.}
  (A--C) Throughput, TTFT, and TPOT for shared-request replay (Table~\ref{tab:efficiency});
  circles and diamonds denote mean and P95 latency. Connectors are not confidence intervals.
  (D) Pro seed 2, all 80 episodes: SFT-to-OPD change in turns and output.
  Dashed lines indicate equal mean reply length.}
  \label{fig:inference-efficiency}
\end{figure*}

\begin{table*}[t]
\centering
\caption{\textbf{Output length and interaction turns.}
(a) Pro seed 2, 80 episodes; (b) Plus, 700 cases. Both include failures and timeouts.
Length is tokens/response, turns are per episode, and output is k tokens/episode
(k = 1,000). Bold marks comparable column minima.
$\dagger$: nine cancelled teacher requests lack token records; length uses complete
replies and output is a lower bound. Counting details: Section~\ref{sec:efficiency}.}
\label{tab:token-efficiency}
\footnotesize
\setlength{\tabcolsep}{3pt}
\renewcommand{\arraystretch}{1.15}
\begin{tabular*}{\textwidth}{@{\extracolsep{\fill}}l*{6}{r}@{}}
\toprule
Planner & \multicolumn{3}{c}{(a) Pro: all attempts}
& \multicolumn{3}{c}{(b) Plus subset (700)} \\
\cmidrule(lr){2-4}\cmidrule(lr){5-7}
 & Length $\downarrow$ & Turns $\downarrow$ & Output $\downarrow$
 & Length $\downarrow$ & Turns $\downarrow$ & Output $\downarrow$ \\
\midrule
Teacher (27B) & \textbf{215.71} & \textbf{33.15} & \textbf{7.151}
& 195.36$^{\dagger}$ & \textbf{38.63} & $\geq 7.544^{\dagger}$ \\
Initial planner (4B) & 302.76 & 50.65 & 15.335
& 386.85 & 53.67 & 20.761 \\
SFT (4B) & 297.84 & 42.76 & 12.736
& 485.90 & 42.98 & 20.882 \\
\midrule
\textbf{OPD (ours, 4B)} & 249.21 & 38.85 & 9.682
& 286.64 & 42.86 & 12.285 \\
\bottomrule
\end{tabular*}
\end{table*}

\paragraph{Models.}
We compare the Qwen3.6-27B teacher~\cite{qwen2026qwen36} and three Qwen3.5-4B
planners~\cite{qwen2026qwen35}: initial, SFT, and OPD. The initial planner uses the released post-trained checkpoint
without our SFT or OPD updates. In a second teacher--student pair, we train Qwen3.5-9B
with the same SFT and OPD hyperparameters as the 4B student, using Qwen3.8-27B~\cite{qwen2026qwen38}
as its teacher. We assess SFT and OPD within each pair. All use the same harness tools
and frozen $\pi_{\mathrm{RLinf}}$ executor: the $\pi_{0.5}$-based
\texttt{pi05\_libero130\_fullshot} checkpoint, pretrained on original
LIBERO-130~\cite{zhang2026harnessvla}.

\paragraph{Memory protocol.}
On LIBERO-Pro, all planners share the GPT-5.5-generated memory officially released
with RPent~\cite{zhang2026harnessvla}. On LIBERO-Plus, all planners instead share
our own memory bank, constructed by the frozen teacher from rollouts in LIBERO-Plus
scenes before formal evaluation. Model weights and memory remain fixed during
scored episodes. Plus evaluation thus uses benchmark-specific memory from prior
scene interactions, while Plus scenes are excluded from student weight training
and checkpoint selection.

Training uses a separate bank $\mathcal M_{\mathrm L}$ built by the frozen teacher
from original LIBERO training rollouts. Successful trajectories supply task memory;
successes and failures supply global lessons~\cite{zhang2026harnessvla}. This bank
is frozen before demonstration collection and shared by SFT, OPD, and validation.

\paragraph{Optimization.}
SFT updates the student's language model and visual merger while freezing its vision
encoder; OPD updates all three components. The teacher remains frozen.

\emph{SFT} uses successful teacher demonstrations and AdamW with learning rate
$10^{-5}$, a global batch of 64 target turns, no weight decay, and gradient clipping at 1.0.
The moment decay rates $(\beta_1,\beta_2)=(0.9,0.999)$ average gradients and squared
gradients; $\epsilon=10^{-8}$ stabilizes the denominator.
The learning rate uses 10 warmup updates followed by cosine decay to $10^{-6}$
over the 626-update schedule; we use checkpoints 200 and 400 as specified above.
Cross-entropy averages over the batch's target-response tokens, with masking
as defined in Section~\ref{sec:sft-initialization}.

\emph{OPD} is implemented in verl~\cite{sheng2025hybridflow} and uses AdamW
with constant learning rate $10^{-6}$, weight decay 0.01,
no warmup, and the same moment parameters, $\epsilon$, and gradient clipping as SFT.
Each batch contains 64 fresh episodes and supports one optimizer update;
the evaluated 50-update checkpoint therefore uses 3,200 episodes.
Rollouts use temperature 0.7, top-$p$ 0.8, top-$k$ 20, repetition penalty 1.0,
and engine seed 42, with the dedicated thinking mode disabled
(\texttt{thinking=false}). This does not mask analysis text in generated replies.
The initial prompt is limited to 32,768 tokens. The subsequent episode stream is
capped at 95,000 tokens, including generated responses and masked tool, context,
and image tokens; this is an episode budget, not a per-response generation limit.
The model context limit is 127,769 tokens. Failed and length-capped episodes with
response targets remain in training. We optimize Equation~\ref{eq:opd} with fixed
teacher targets, using $K=32$, log-probability floor $\ell_{\min}=-50$,
and per-position loss cap $C=10$. Specifically, the probabilities in
Equation~\ref{eq:opd} use $\bar p_A=\exp(\max\{\log p_A,\ell_{\min}\})$
for $A\in\{\mathrm T,\mathrm S\}$, without subsequent renormalization.
Teacher and student loss temperatures are
1.0 and 0.7, respectively.

\paragraph{Evaluation settings.}
Pro evaluates 80 Task/Swap configurations across four suites on seeds 1--10, for 800
episodes~\cite{zhou2025liberopro}. For Plus~\cite{fei2025liberoplus}, we use CaPtain's released
700-case subset~\cite{fan2026captainpipelineposttrainingcodeaspolicy}: 25 cases
from each combination of seven perturbation categories and four base suites
(Spatial, Object, Goal, and LIBERO-10), giving 100 cases per category.
We retain the listed task IDs, initial-state index 0, and environment seed 11,
and run one episode per case. All planners share the evaluation cells,
executor, and limits: 100 planner turns, 7,200 seconds per episode, and 32,768 generated
tokens per response, with resets disabled. Pro decoding uses temperature 0.7,
top-$p$ 0.8, top-$k$ 20, repetition penalty 1.0, and generation seed 3407.
Presence penalty is 1.1 for OPD and left unset (default 0) for the initial planner,
SFT, and teacher. These settings apply to both closed-loop Pro evaluation and
request replay. We use low reasoning effort and do not send prior thinking back
in subsequent requests. On Plus, OPD uses presence penalty 1.3, differing from
the original Initial and SFT settings. Infrastructure-error episodes are rerun,
with each of the 700 unique cases counted once.

\subsection{Task capability (RQ1)}
\label{sec:diagnostic}

Success is determined by the environment's completion signal, with all planned
episodes weighted equally (Tables~\ref{tab:diagnostic} and~\ref{tab:plus}).
For the balanced Plus subset, overall success averages the seven category rates.

\paragraph{OPD outperforms offline SFT.}
On the same 800 Pro episodes, 4B OPD improves success from SFT's
57.375\% to 65.125\% (521/800), a gain of
7.75 percentage points (Table~\ref{tab:diagnostic}). OPD outperforms SFT in seven of
the eight Task/Swap conditions and ties on Spatial Task, with the largest gain on
LIBERO-10 Swap (21 percentage points).

On the LIBERO-Plus subset, 4B OPD improves success from SFT's 55.14\%
to 59.57\% (417/700), a 4.43-point gain
(Table~\ref{tab:plus}). OPD leads SFT in five of seven perturbation categories
with the largest gain on Background (18 points); SFT remains stronger on
Language and Layout.

For the Qwen3.8-27B--Qwen3.5-9B pair, OPD raises Pro success from 65.1\%
to 68.6\%, improving six of eight Task/Swap conditions. On Plus, it raises
success from 65.71\% to 68.71\% and improves all seven perturbation categories.
OPD therefore outperforms the respective SFT baseline in both teacher--student
pairs on both benchmarks. For the 4B student, the teacher--student gap shrinks
from 13.25 to 5.50 points on Pro and from 7.57 to 3.14 points on Plus.
For the 9B pair on Plus, OPD similarly narrows the gap to the 71.57\% teacher
from 5.86 to 2.86 points.
SFT learns replies from fixed teacher trajectories, whereas OPD obtains teacher
targets on the observations and response prefixes produced by the student's own
decisions. These gains support supervision on student histories.

\paragraph{LIBERO-trained planners transfer to Pro and Plus.}
All SFT and OPD weight training uses original LIBERO-130, and the same selected
checkpoint is evaluated on both benchmarks. Pro task variants and Plus
perturbations are excluded from weight training and checkpoint selection.
Both methods improve over the initial 4B planner, which achieves only 35.5\%
on Pro and 25.14\% on Plus. With OPD, the initial 9B planner also improves
from 18.9\% to 68.6\% on Pro and from 33.14\% to 68.71\% on Plus.
The learned planning capability therefore transfers
beyond the training configurations, with OPD providing additional gains over
SFT on both benchmarks. Evaluation uses shared benchmark-specific memory
as described in Section~\ref{sec:benchmark}.

\subsection{Inference efficiency (RQ2)}
\label{sec:efficiency}

We measure inference speed on shared requests
(Table~\ref{tab:efficiency}, Figure~\ref{fig:inference-efficiency}) and output and
interaction costs during closed-loop evaluation (Table~\ref{tab:token-efficiency}).

\paragraph{Compact models reduce inference latency.}
To compare speed under matched hardware and serving conditions, all planners replay
the same 32 recorded LIBERO-Pro multimodal requests, including retrieved memory,
on two A800 GPUs with tensor parallelism 2 and concurrency 8, using the per-planner
Pro decoding settings in Section~\ref{sec:benchmark}. Prefix caching is disabled
for all three models. Tokens per second (TPS)
divides total output tokens by elapsed time
from the first submission to the last completion. Time to first token (TTFT)
includes queueing and prefill. Time per output token (TPOT) divides the interval
between the first and last tokens by output length minus one; responses shorter
than two tokens are excluded. Client-side streaming timestamps yield aggregate
TPS and mean/P95 TTFT and TPOT. Timing excludes environment execution,
weight loading, and warmup.

Qwen3.5-4B delivers 94.68 tokens/s, compared with 66.10 tokens/s for
Qwen3.5-9B and 30.02 tokens/s for Qwen3.6-27B
(Table~\ref{tab:efficiency}), giving 3.15$\times$ the 27B model's throughput.
Its mean TTFT falls from 25.37 to 8.30 seconds and mean TPOT from 174.48 to
39.42 ms/token, with lower P95 values for both metrics. The compact model thus
reduces both the initial response delay and subsequent token-generation latency
in this replay. These results characterize deployment speed across models;
the interaction costs of SFT and OPD are compared separately below.

\paragraph{OPD reduces output costs on both benchmarks.}
Table~\ref{tab:token-efficiency} and Figure~\ref{fig:inference-efficiency}D measure the work required during interaction on
the 80 Pro episodes at seed 2; the table also reports all 700 Plus cases.
One planner turn is one response, including
memory-read and other tool calls, rather than an executor action step.
Native token counts include analysis text, tool calls, and partial outputs;
Plus counts exclude infrastructure-retry overhead.
Response length averages over responses; turns and total output average over episodes.
Both benchmarks include all evaluated episodes, including failures and timeouts.
Nine cancelled teacher requests on Plus lack token records: teacher response
length uses complete replies, turns include cancelled requests, and total output
is a lower bound. Plus length and output are therefore not ranked across all models.

On Pro, OPD averages 38.85 planner turns and 9.682k output
tokens per episode across all attempts,
9.1\% and 24.0\% below SFT, respectively. Mean response length also decreases from 297.84 to 249.21 tokens. The output savings therefore combine fewer planner calls with shorter replies.

On Plus, OPD reduces output from 20.882k to 12.285k tokens per episode
(41.2\%) relative to SFT, while turns remain nearly unchanged (42.98 vs.\ 42.86).
The reduction comes from shorter responses (485.90 vs.\ 286.64 tokens), rather
than fewer interactions. OPD lowers output costs on both benchmarks, but the
reduction in planner calls is concentrated on Pro.
Fewer calls reduce repeated context processing and request overhead, while
shorter replies reduce decoding work.

This distinction connects to the two levels of OPD supervision: teacher targets
cover both student-generated response prefixes and the observations reached at
later turns, while SFT fits replies along fixed demonstration histories.
The observed savings are consistent with changes at both levels on Pro and
primarily within responses on Plus.
Pro's Task/Swap changes emphasize scene-dependent decisions, whereas Plus also
perturbs perception and execution conditions~\cite{zhou2025liberopro,fei2025liberoplus}.
These additional demands may limit reductions in interaction count even when
replies become shorter.

\FloatBarrier

\section{Conclusion}
\label{sec:conclusion}

We apply on-policy distillation to embodied planners, aligning teacher supervision
with the interaction histories generated by the student. Across two teacher--student
pairs, OPD outperforms offline SFT on LIBERO-Pro and the LIBERO-Plus subset after training on
original LIBERO, under shared benchmark-specific memory protocols. The 4B student
also reduces output-token costs relative to SFT while retaining its inference-speed
advantage over the larger teacher. These results establish on-policy distillation
as an effective approach to transferring large-model planning capabilities to
compact embodied agents.

\section*{LLM Usage Statement}
We used generative AI tools to improve the readability and clarity of the manuscript,
including language editing and suggestions on presentation.
All AI-assisted revisions were reviewed by the authors, who take full responsibility
for the final content of this work.

{\small
\bibliographystyle{ieeenat_fullname}
\bibliography{main}

\begin{thebibliography}{29}
\providecommand{\natexlab}[1]{#1}
\providecommand{\url}[1]{\texttt{#1}}
\expandafter\ifx\csname urlstyle\endcsname\relax
  \providecommand{\doi}[1]{doi: #1}\else
  \providecommand{\doi}{doi: \begingroup \urlstyle{rm}\Url}\fi

\bibitem[Agarwal et~al.(2024)Agarwal, Vieillard, Zhou, Stanczyk, Ramos~Garea, Geist, and Bachem]{agarwal2024gkd}
Rishabh Agarwal, Nino Vieillard, Yongchao Zhou, Piotr Stanczyk, Sabela Ramos~Garea, Matthieu Geist, and Olivier Bachem.
\newblock {On-Policy Distillation of Language Models: Learning from Self-Generated Mistakes}.
\newblock In \emph{International Conference on Learning Representations}, pages 21246--21263, 2024.

\bibitem[Black et~al.(2025{\natexlab{a}})Black, Brown, Darpinian, Dhabalia, Driess, Esmail, Equi, Finn, Fusai, Galliker, Ghosh, Groom, Hausman, ichter, Jakubczak, Jones, Ke, LeBlanc, Levine, Li-Bell, Mothukuri, Nair, Pertsch, Ren, Shi, Smith, Springenberg, Stachowicz, Tanner, Vuong, Walke, Walling, Wang, Yu, and Zhilinsky]{physicalintelligence2025pi05}
Kevin Black, Noah Brown, James Darpinian, Karan Dhabalia, Danny Driess, Adnan Esmail, Michael~Robert Equi, Chelsea Finn, Niccolo Fusai, Manuel~Y. Galliker, Dibya Ghosh, Lachy Groom, Karol Hausman, brian ichter, Szymon Jakubczak, Tim Jones, Liyiming Ke, Devin LeBlanc, Sergey Levine, Adrian Li-Bell, Mohith Mothukuri, Suraj Nair, Karl Pertsch, Allen~Z. Ren, Lucy~Xiaoyang Shi, Laura Smith, Jost~Tobias Springenberg, Kyle Stachowicz, James Tanner, Quan Vuong, Homer Walke, Anna Walling, Haohuan Wang, Lili Yu, and Ury Zhilinsky.
\newblock {$\pi_{0.5}$: a Vision-Language-Action Model with Open-World Generalization}.
\newblock In \emph{Proceedings of The 9th Conference on Robot Learning}, pages 17--40. PMLR, 2025{\natexlab{a}}.

\bibitem[Black et~al.(2025{\natexlab{b}})Black, Brown, Driess, Esmail, Equi, Finn, Fusai, Groom, Hausman, Ichter, Jakubczak, Jones, Ke, Levine, Li-Bell, Mothukuri, Nair, Pertsch, Shi, Smith, Tanner, Vuong, Walling, Wang, and Zhilinsky]{black2025pi0}
Kevin Black, Noah Brown, Danny Driess, Adnan Esmail, Michael~Robert Equi, Chelsea Finn, Niccolo Fusai, Lachy Groom, Karol Hausman, Brian Ichter, Szymon Jakubczak, Tim Jones, Liyiming Ke, Sergey Levine, Adrian Li-Bell, Mohith Mothukuri, Suraj Nair, Karl Pertsch, Lucy~Xiaoyang Shi, Laura Smith, James Tanner, Quan Vuong, Anna Walling, Haohuan Wang, and Ury Zhilinsky.
\newblock {{$\pi_0$: A Vision-Language-Action Flow Model for General Robot Control}}.
\newblock In \emph{Proceedings of Robotics: Science and Systems}, LosAngeles, CA, USA, 2025{\natexlab{b}}.

\bibitem[Chen et~al.(2026)Chen, Bai, Cao, Zeng, Lin, Lin, Liang, Ma, Huang, and Shou]{chen2026show}
Yanzhe Chen, Zechen Bai, Zhijun Cao, Wenzheng Zeng, Kevin~Qinghong Lin, Yiqi Lin, Guoqiang Liang, Kevin~Yuchen Ma, Qiming Huang, and Mike~Zheng Shou.
\newblock Show-harness: Just a vlm agent can play robots.
\newblock \emph{arXiv preprint arXiv:2609.10522}, 2026.

\bibitem[Fan et~al.(2026)Fan, He, Jiang, Wu, Wang, and Yue]{fan2026captainpipelineposttrainingcodeaspolicy}
Yijia Fan, Xilin He, Yilei Jiang, Dongming Wu, Jiaxu Wang, and Xiangyu Yue.
\newblock {CaPtain: A Pipeline for Post-Training Code-as-Policy Robot Agents}, 2026.

\bibitem[Fei et~al.(2026)Fei, Wang, Shi, Dai, Cai, Qian, Ji, He, Zhang, Fei, Fu, Gong, and Qiu]{fei2025liberoplus}
Senyu Fei, Siyin Wang, Junhao Shi, Zihao Dai, Jikun Cai, Pengfang Qian, Li Ji, Xinzhe He, Shiduo Zhang, Zhaoye Fei, Jinlan Fu, Jingjing Gong, and Xipeng Qiu.
\newblock {LIBERO-Plus: A Progressive Robustness Benchmark for Visual-Language-Action Models}.
\newblock In \emph{Proceedings of the IEEE/CVF Conference on Computer Vision and Pattern Recognition (CVPR)}, pages 38574--38583, 2026.

\bibitem[Fu et~al.(2026)Fu, Yu, El-Refai, Kou, Xue, Huang, Xiao, Wang, Niu, Li, Shi, Wu, Sastry, Zhu, Goldberg, and Fan]{fu2026capx}
Letian Fu, Justin Yu, Karim El-Refai, Ethan Kou, Haoru Xue, Huang Huang, Wenli Xiao, Guanzhi Wang, Dantong Niu, Fei-Fei Li, Guanya Shi, Jiajun Wu, Shankar Sastry, Yuke Zhu, Ken Goldberg, and Linxi~"Jim" Fan.
\newblock {CaP-X: A Framework for Benchmarking and Improving Coding Agents for Robot Manipulation}, 2026.

\bibitem[Hung et~al.(2025)Hung, Sun, Hong, Zadeh, Li, Tan, Majumder, and Poria]{hung2025nora}
Chia-Yu Hung, Qi Sun, Pengfei Hong, Amir Zadeh, Chuan Li, U-Xuan Tan, Navonil Majumder, and Soujanya Poria.
\newblock {NORA: A Small Open-Sourced Generalist Vision Language Action Model for Embodied Tasks}, 2025.

\bibitem[Jiang et~al.(2026)Jiang, Xie, Ji, Yu, Zhou, Chen, Gao, Xie, Xu, Gao, Wang, Li, Zhao, and Yu]{jiang2026repair}
Zhennan Jiang, Tingying Xie, Shilong Ji, Shu'ang Yu, Tianxing Zhou, Yuhui Chen, Jiahuan Gao, Kaizhi Xie, Yuanfan Xu, Feng Gao, Yu Wang, Haoran Li, Dongbin Zhao, and Chao Yu.
\newblock {Beyond Policy Patches: Distilling RL Specialists into Vision-Language-Action Policies}, 2026.

\bibitem[Kim et~al.(2025)Kim, Pertsch, Karamcheti, Xiao, Balakrishna, Nair, Rafailov, Foster, Sanketi, Vuong, Kollar, Burchfiel, Tedrake, Sadigh, Levine, Liang, and Finn]{kim2024openvla}
Moo~Jin Kim, Karl Pertsch, Siddharth Karamcheti, Ted Xiao, Ashwin Balakrishna, Suraj Nair, Rafael Rafailov, Ethan~P Foster, Pannag~R Sanketi, Quan Vuong, Thomas Kollar, Benjamin Burchfiel, Russ Tedrake, Dorsa Sadigh, Sergey Levine, Percy Liang, and Chelsea Finn.
\newblock {OpenVLA: An Open-Source Vision-Language-Action Model}.
\newblock In \emph{Proceedings of The 8th Conference on Robot Learning}, pages 2679--2713. PMLR, 2025.

\bibitem[Lee et~al.(2026)Lee, Duan, Fang, Deng, Liu, Li, Fang, Zhang, Wang, Lee, Han, Pumacay, Wu, Hendrix, Farley, Vanderbilt, Farhadi, Fox, and Krishna]{lee2025molmoact}
Jason Lee, Jiafei Duan, Haoquan Fang, Yuquan Deng, Shuo Liu, Boyang Li, Bohan Fang, Jieyu Zhang, Yi~Ru Wang, Sangho Lee, Winson Han, Wilbert Pumacay, Angelica Wu, Rose Hendrix, Karen Farley, Eli Vanderbilt, Ali Farhadi, Dieter Fox, and Ranjay Krishna.
\newblock {MolmoAct: Action Reasoning Models that can Reason in Space}.
\newblock In \emph{2026 IEEE International Conference on Robotics and Automation (ICRA)}, pages 2585--2592. IEEE, 2026.

\bibitem[Lin et~al.(2020)Lin, Wohlwend, Chen, and Lei]{lin2020imitkd}
Alexander Lin, Jeremy Wohlwend, Howard Chen, and Tao Lei.
\newblock Autoregressive knowledge distillation through imitation learning.
\newblock In \emph{Proceedings of the 2020 Conference on Empirical Methods in Natural Language Processing ({EMNLP})}, pages 6121--6133, Online, 2020. Association for Computational Linguistics.

\bibitem[Liu et~al.(2023)Liu, Zhu, Gao, Feng, Liu, Zhu, and Stone]{liu2023libero}
Bo Liu, Yifeng Zhu, Chongkai Gao, Yihao Feng, Qiang Liu, Yuke Zhu, and Peter Stone.
\newblock {LIBERO: Benchmarking Knowledge Transfer for Lifelong Robot Learning}.
\newblock In \emph{Advances in Neural Information Processing Systems}, pages 44776--44791. Curran Associates, Inc., 2023.

\bibitem[Liu et~al.(2026)Liu, Li, Yao, Shi, Zhou, Huang, Huang, and Mao]{liu2026guava}
Haowen Liu, Xirui Li, Shaoxiong Yao, Peng Shi, Tianyi Zhou, Jia-Bin Huang, Furong Huang, and Jiayuan Mao.
\newblock {Guava: Distilling Frontier VLMs into a Compact Agent through a Robotic Manipulation Harness}, 2026.

\bibitem[Lu et~al.(2026)Lu, Wu, Kou, Lin, Fu, Xiao, Mandlekar, Xu, Shi, Goldberg, Chen, Chowdhury, Kautz, Zhu, Fan, and Wang]{lu2026aspire}
Runyu Lu, Yubo Wu, Ethan Kou, Haotian Lin, Letian Fu, Wenli Xiao, Ajay Mandlekar, Yinzhen Xu, Guanya Shi, Ken Goldberg, Ang Chen, Mosharaf Chowdhury, Jan Kautz, Yuke Zhu, Linxi~"Jim" Fan, and Guanzhi Wang.
\newblock Aspire: Agentic /skills discovery for robotics.
\newblock \emph{arXiv preprint arXiv:2607.00272}, 2026.

\bibitem[{Qwen Team}(2026{\natexlab{a}})]{qwen2026qwen35}
{Qwen Team}.
\newblock {{Qwen3.5}: Towards Native Multimodal Agents}, 2026{\natexlab{a}}.

\bibitem[{Qwen Team}(2026{\natexlab{b}})]{qwen2026qwen36}
{Qwen Team}.
\newblock {{Qwen3.6-27B}: Flagship-Level Coding in a {27B} Dense Model}, 2026{\natexlab{b}}.

\bibitem[{Qwen Team}(2026{\natexlab{c}})]{qwen2026qwen38}
{Qwen Team}.
\newblock {Qwen3.8-Max}: A new bar for coding and cowork, 2026{\natexlab{c}}.

\bibitem[Ravichandran et~al.(2025)Ravichandran, Hounie, Cladera, Ribeiro, Pappas, and Kumar]{ravichandran2025prism}
Zachary Ravichandran, Ignacio Hounie, Fernando Cladera, Alejandro Ribeiro, George~J. Pappas, and Vijay Kumar.
\newblock {Distilling On-device Language Models for Robot Planning with Minimal Human Intervention}.
\newblock In \emph{Proceedings of The 9th Conference on Robot Learning}, pages 4859--4884. PMLR, 2025.

\bibitem[Ross et~al.(2011)Ross, Gordon, and Bagnell]{ross2011dagger}
Stephane Ross, Geoffrey Gordon, and Drew Bagnell.
\newblock {A Reduction of Imitation Learning and Structured Prediction to No-Regret Online Learning}.
\newblock In \emph{Proceedings of the Fourteenth International Conference on Artificial Intelligence and Statistics}, pages 627--635, Fort Lauderdale, FL, USA, 2011. PMLR.

\bibitem[Sheng et~al.(2025)Sheng, Zhang, Ye, Wu, Zhang, Zhang, Peng, Lin, and Wu]{sheng2025hybridflow}
Guangming Sheng, Chi Zhang, Zilingfeng Ye, Xibin Wu, Wang Zhang, Ru Zhang, Yanghua Peng, Haibin Lin, and Chuan Wu.
\newblock {HybridFlow: A Flexible and Efficient RLHF Framework}.
\newblock In \emph{Proceedings of the Twentieth European Conference on Computer Systems}, pages 1279--1297. ACM, 2025.

\bibitem[Sun et~al.(2026)Sun, Xu, Cao, Liu, Sun, Pang, Zhang, Yang, Pang, He, Yuan, and Chen]{sun2026atomvla}
Xiaoquan Sun, Zetian Xu, Chen Cao, Zonghe Liu, Yihan Sun, Jingrui Pang, Ruijian Zhang, Zhen Yang, Kang Pang, Dingxin He, Mingqi Yuan, and Jiayu Chen.
\newblock {AtomVLA: Scalable Post-Training for Robotic Manipulation via Predictive Latent World Models}, 2026.

\bibitem[Yu et~al.(2026)Yu, Wang, Guo, Lin, Xu, Zang, Zhang, Wu, Zhu, Hu, Huang, Wei, Xie, Yang, Dai, Xu, Du, Wang, Fu, Shi, Liu, Chen, Liu, Liu, Li, Yang, Yang, Dai, and Wang]{yu2026rlinf}
Chao Yu, Yuanqing Wang, Zhen Guo, Hao Lin, Si Xu, Hongzhi Zang, Quanlu Zhang, Yongji Wu, Chunyang Zhu, Junhao Hu, Zixiao Huang, Mingjie Wei, Yuqing Xie, Ke Yang, Bo Dai, Zhexuan Xu, Jiakun Du, Xiangyuan Wang, Xu Fu, Letong Shi, Zhihao Liu, Kang Chen, Weilin Liu, Gang Liu, Boxun Li, Jianlei Yang, Zhi Yang, Guohao Dai, and Yu Wang.
\newblock {{RLinf}: Flexible and Efficient {Large-Scale} Reinforcement Learning via {Macro-to-Micro} Flow Transformation}.
\newblock In \emph{20th USENIX Symposium on Operating Systems Design and Implementation (OSDI 26)}, pages 829--846, Seattle, WA, 2026. USENIX Association.

\bibitem[Zhang et~al.(2026{\natexlab{a}})Zhang, Ge, Yoo, Fu, Yang, Liu, Saravanan, Yin, Yu, Niu, Wang, Herzig, Goldberg, Bai, Chan, Stoica, Kanazawa, Lei, Feng, and Darrell]{zhang2026rats}
Junyi Zhang, Jiaxin Ge, Hanjun Yoo, Letian Fu, Zihan Yang, Yaowei Liu, Raj Saravanan, Shaofeng Yin, Justin Yu, Dantong Niu, Zirui Wang, Roei Herzig, Ken Goldberg, Yutong Bai, David~M. Chan, Ion Stoica, Angjoo Kanazawa, Jiahui Lei, Haiwen Feng, and Trevor Darrell.
\newblock {Playful Agentic Robot Learning}, 2026{\natexlab{a}}.

\bibitem[Zhang et~al.(2026{\natexlab{b}})Zhang, Cao, Jiang, Zi, Zhou, Liu, Li, Li, and Gao]{zhang2026proteinopd}
Yulin Zhang, He Cao, Zihao Jiang, Chenyi Zi, Zhipeng Zhou, Zijing Liu, Yu Li, Jia Li, and Ziqi Gao.
\newblock {ProteinOPD: Towards Effective and Efficient Preference Alignment for Protein Design}, 2026{\natexlab{b}}.

\bibitem[Zhang et~al.(2026{\natexlab{c}})Zhang, Zhang, Gao, Li, Liu, Nie, Zhu, Qiu, Yan, Liu, Tang, Rao, Fang, Wei, Wang, Ding, and Yu]{zhang2026harnessvla}
Yixian Zhang, Huanming Zhang, Feng Gao, Xiao Li, Zhihao Liu, Yi Nie, Chunyang Zhu, Jiaxing Qiu, Yuchen Yan, Jiyuan Liu, Wenhao Tang, Jiaji Rao, Zhengru Fang, Changxu Wei, Yu Wang, Wenbo Ding, and Chao Yu.
\newblock {Harness VLA: Steering Frozen VLAs into Reliable Manipulation Primitives via Memory-Guided Agents}, 2026{\natexlab{c}}.

\bibitem[Zheng et~al.(2026)Zheng, Li, Wang, Liu, Kang, Feng, Zheng, Zou, Chen, Zeng, Wang, Zhang, Liu, and Zhan]{zheng2025xvla}
Jinliang Zheng, Jianxiong Li, Zhihao Wang, Dongxiu Liu, Xirui Kang, Yuchun Feng, Yinan Zheng, Jiayin Zou, Yilun Chen, Jia Zeng, Tai Wang, Ya-Qin Zhang, Jingjing Liu, and Xianyuan Zhan.
\newblock {X-VLA: Soft-Prompted Transformer as Scalable Cross-Embodiment Vision-Language-Action Model}.
\newblock In \emph{International Conference on Learning Representations}, pages 60580--60606, 2026.

\bibitem[Zhong et~al.(2026)Zhong, Yan, Li, He, Zhang, and Li]{zhong2026vlaopd}
Zhide Zhong, Haodong Yan, Junfeng Li, Junjie He, Tianran Zhang, and Haoang Li.
\newblock {VLA-OPD: Bridging Offline SFT and Online RL for Vision-Language-Action Models via On-Policy Distillation}, 2026.

\bibitem[Zhou et~al.(2026)Zhou, Xu, Tie, Chen, Zhang, Chu, Zhou, and Sun]{zhou2025liberopro}
Xueyang Zhou, Yangming Xu, Guiyao Tie, Yongchao Chen, Guowen Zhang, Duanfeng Chu, Pan Zhou, and Lichao Sun.
\newblock {LIBERO-PRO: Towards Robust and Fair Evaluation of Vision-Language-Action Models Beyond Memorization}, 2026.

\end{thebibliography}
}
\clearpage
\onecolumn
\appendix
\section{Notation and interaction hierarchy}
An episode is a complete task attempt. It contains planner turns, each producing
one response composed of tokens. Tool calls within a response can retrieve
information or invoke multiple robot control steps. Token positions are indices
in these responses, not physical coordinates. Table~\ref{tab:notation} collects
the quantities used in the method and training configuration.

\begin{table}[h]
\centering
\caption{\textbf{Notation.} Episode indices are implicit in turn-level quantities.}
\label{tab:notation}
\small
\renewcommand{\arraystretch}{1.12}
\begin{tabularx}{\textwidth}{@{}lX@{}}
\toprule
Symbol & Meaning in embodied planning and distillation \\
\midrule
\multicolumn{2}{@{}l}{\textbf{Interaction and trajectories}} \\
$e$ & Episode index in a rollout batch; each episode is one task attempt. \\
$t$ & Planner-turn index within an episode, not a low-level control-step index. \\
$c_t$ & Input context: task instruction, visual observations, available robot state, prior replies, tool feedback, and retrieved memory. \\
$y_t$ & Generated response at turn $t$, containing planning text and tool calls. \\
$a_t$ & Tool calls contained in $y_t$, including memory, perception, analytic motion, and VLA calls. \\
$f_t$ & Returned tool feedback, such as images, retrieval results, or execution errors. \\
$\tau$ & Interaction trajectory: the ordered records $(c_t,y_t,f_t)$ of an episode. \\
$\mathcal M_{\mathrm L}$ & Read-only training memory built from teacher rollouts on the original LIBERO training split; shared by SFT, OPD, and validation. \\
$n$, $y_{t,<n}$ & Token index within a reply and the reply tokens preceding that index. \\
$i=(e,t,n)$ & One response-token position, identified by episode, turn, and token index. \\
$s_i=(c_t,y_{t,<n})$ & Multimodal context and student response prefix used by both models to predict the next token. \\
\midrule
\multicolumn{2}{@{}l}{\textbf{Teacher and student predictions}} \\
$\mathrm T$, $\mathrm S$ & Teacher and student identifiers; neither denotes a trajectory length. \\
$p_{\mathrm T}$, $p_{\mathrm S}^{\theta}$ & Frozen teacher and trainable student next-token distributions. \\
$\theta$, $\theta_k$ & Student parameters and their values before optimizer update $k$. \\
$k$ & OPD optimizer-update index; each update uses one fresh rollout batch. \\
$\mathbb V$, $v$ & Shared token vocabulary and a candidate next-token ID. \\
\midrule
\multicolumn{2}{@{}l}{\textbf{Loss and parameter updates}} \\
$\mathcal I_k$, $M_k$ & Retained response-token positions in batch $k$ and their count, $M_k=|\mathcal I_k|$. Generated analysis text and tool calls are included; context, tool returns, and padding are excluded. \\
$S_i$, $K$ & Teacher top-$K$ candidate token IDs at $s_i$; $K=32$. Selected probabilities are not renormalized over this set. \\
$\ell_{\min}$ & Numerical log-probability floor, set to $-50$. \\
$\bar p_{\mathrm T}$, $\bar p_{\mathrm S}^{\theta}$ & Teacher and student probabilities after flooring: $\bar p=\exp(\max\{\log p,\ell_{\min}\})$. \\
$C$ & Per-position loss cap, set to $10$; each truncated KL contribution is clipped to $[0,C]$. \\
$\mathcal L_{\mathrm{OPD}}$ & Clipped, truncated forward-KL surrogate averaged over retained student response tokens. \\
\bottomrule
\end{tabularx}
\end{table}

Note that $s_i$ is a prediction prefix and $S_i$ a candidate token set;
$k$ indexes updates, whereas $K$ counts candidates per position.

\end{document}